\documentclass[11pt]{article}
\usepackage[margin=1in]{geometry}
\usepackage[T1]{fontenc}
\usepackage{lmodern,microtype,amsmath,amssymb,booktabs,graphicx,hyperref,xcolor,enumitem}
\usepackage[section]{placeins}

\usepackage[numbers,sort&compress]{natbib}
\newcommand{\repourl}{\href{https://github.com/kianaaa19/whadro}{\texttt{github.com/kianaaa19/whadro}}}
\newcommand{\whadro}{\textsc{Whadro}}
\newcommand{\E}{\mathbb{E}}
\newcommand{\CVaR}{\mathrm{CVaR}}
\title{\whadro: Weather-Uncertainty-Aware, Hotel-Anchored Dynamic Route Optimization for One-Day Tourist Itineraries}
\author{Santanam Wishal\\ \small Asia Cyber University\\ \small \texttt{santawishal17@gmail.com}
\and Charlene Silver\\ \small Pelita Harapan University\\ \small \texttt{charlenesuhardjo@gmail.com}}
\date{13 December 2026}
\begin{document}
\maketitle
\begin{abstract}
We study one-day itinerary planning as a time-dependent orienteering problem with time windows that starts and ends at the traveler's hotel, includes an optional mid-day hotel break that resets fatigue, and takes weather uncertainty from ensemble forecast scenarios. Attraction scores are discounted by a weather-sensitivity factor and aggregated as a convex mix of expected value and lower-tail CVaR. We solve the problem with an adaptive large neighborhood search (ALNS) that includes a joint ``attraction plus break'' insertion move, and we add event-triggered replanning with a plan-stability penalty. We expose the planner to LLM agents through a typed tool layer and an MCP server. On 180 synthetic instances (15--60 candidate attractions, three weather regimes) \whadro{} improves the objective by 20.7\% over an identical ALNS that ignores weather, by 28.6\% over the same planner without the hotel break, and by 12.3\% over a genetic algorithm at $n{=}60$, with paired Wilcoxon $p<0.001$. Against an exact solver on 6--10 attractions, ALNS is within 0.37\% of the optimum on average (optimal on 130 of 150 instances). We also report negative findings: the weather-aware search operators and the CVaR term give no significant benefit over a mean-weather variant in our setting, and adaptive replanning reduces lateness (5.6 to 0.7 minutes) but not realized utility. All experiments use synthetic data; code and results are released for reproduction.
\end{abstract}

\section{Introduction}
Tourists plan a day by choosing which attractions to visit and in what order, under opening hours, travel times, energy, and weather. Itinerary tools that treat these as a static ranking miss three things that matter in practice. First, outdoor attractions are worth much less in rain, and a forecast is a distribution, not a number. Second, a day that starts and ends at a hotel naturally admits a rest stop at the hotel. Third, a plan made in the morning must survive traffic and forecast changes without being rewritten from scratch each time.

We formalize this as a time-dependent orienteering problem with time windows (TD-OPTW) \citep{golden1987,vansteenwegen2011,gunawan2016,verbeeck2014} with weather-dependent scores, and make four contributions:
\begin{enumerate}[nosep]
\item A formulation with a hotel anchor, an optional fatigue-resetting break, hard safety alerts, and scenario-based weather scoring with a CVaR aggregate (Section~\ref{sec:problem}).
\item An ALNS solver with a joint attraction-and-break insertion move (Section~\ref{sec:alg}), checked against an exact solver.
\item Event-triggered replanning with a stability penalty, and a tool/MCP interface for LLM agents (Section~\ref{sec:replan}).
\item A fully reproducible synthetic evaluation, including results that do \emph{not} favor the more elaborate components (Section~\ref{sec:results}).
\end{enumerate}

\section{Related Work}
\textbf{Orienteering and tourist trip design.} The orienteering problem \citep{golden1987} selects a profitable subset of nodes within a travel budget; \citet{vansteenwegen2011} and \citet{gunawan2016} survey variants, and \citet{gavalas2014} survey tourist trip design. Time-dependent travel times follow the FIFO model of \citet{ichoua2003}; \citet{verbeeck2014} give a fast method for the time-dependent orienteering problem and \citet{verbeeck2016} treat stochastic travel times with time windows. \textbf{Weather in itinerary planning.} Closest to our application, \citet{lichoi2026} score attractions with rule-based weather adjustments and optimize multiple objectives with a genetic algorithm on 142 Macao attractions. We read only the publisher's summary page, not the full text, and do not claim to characterize it beyond that. We differ by modeling the forecast as scenarios with a tail-risk aggregate, anchoring the day at a hotel with a break, and replanning during the day. \textbf{ALNS.} Adaptive large neighborhood search \citep{ropke2006,pisinger2007} alternates destroy and repair operators with adaptive weights; we use it as our search engine. \textbf{Risk.} CVaR \citep{rockafellar2000} measures the lower tail of a distribution; we apply it to weather-adjusted scores. Ensemble forecasts and reanalyses \citep{hersbach2020} are the kind of source our scenario input is designed for, although our experiments use synthetic scenarios.

\section{Problem Formulation}\label{sec:problem}
\paragraph{Instance.} A hotel $h$ and a set of POIs $P$. POI $i$ has a base reward $R_i$, a visit duration $d_i$, an opening window $[o_i,c_i]$, an outdoor flag, and weather sensitivities. The day runs from $t_0$ to $t_{\mathrm{end}}$. Travel time $\tau(i,j,t)$ depends on departure time and satisfies FIFO (leaving later never arrives earlier).

\paragraph{Route.} A route is a sequence of POIs starting and ending at $h$, optionally containing one \textsc{break} token (a stay at the hotel of configurable length). Waiting for a window to open is allowed up to a maximum wait (45 min). Continuous activity time is capped by a fatigue limit (360 min) that a break resets. An outdoor POI is infeasible while a safety alert covers its visit. The empty route is always feasible.

\paragraph{Weather score.} The forecast is a set of scenarios $k$ with probabilities $\pi_k$. In scenario $k$ the weather multiplier at a visit window is $W_k=\prod_m(1-\sigma_{m}\,\varphi(x_{k,m}))$, with $\varphi$ a saturating function of the forecast variable $x$ and $\sigma_m$ the POI's sensitivity, averaged over the visit window. The risk-adjusted score is
\begin{equation}
\tilde S_i = R_i\big((1-\lambda)\,\E[W]+\lambda\,\CVaR_\alpha[W]\big),
\end{equation}
where $\CVaR_\alpha$ is the mean of the worst $\alpha$-fraction of scenarios (defaults $\lambda{=}0.3$, $\alpha{=}0.3$).

\paragraph{Objective.} Let $T_{\mathrm{ref}}=60$\,min. For a route $r$ and previous plan $r_{\mathrm{old}}$,
\begin{equation}
F(r)=\sum_{i\in r}\tilde S_i-\beta\frac{T_{\mathrm{travel}}}{T_{\mathrm{ref}}}-\rho\frac{T_{\mathrm{wait}}}{T_{\mathrm{ref}}}-\mu\,\Delta(r,r_{\mathrm{old}})-\gamma\,m(r),
\end{equation}
with $\beta{=}0.5$, $\rho{=}0.1$, $m(r)$ the number of unvisited mandatory POIs, and $\gamma{=}5$. The stability term is $\Delta=(\text{dropped}+\text{added}+\kappa\cdot\text{inversions})/|r_{\mathrm{old}}|$ with $\kappa{=}0.5$; $\mu{=}0$ for the initial plan.

\section{Algorithm}\label{sec:alg}
\paragraph{ALNS.} We start from a greedy insertion solution and iterate: a destroy operator (random, worst, related, weather-risk) removes POIs, and a repair operator (greedy, regret-2, noisy greedy, weather-aware) reinserts them. Operator weights are updated adaptively by roulette selection, and candidates are accepted by simulated annealing. A candidate pool filter drops POIs only for hard infeasibility, since POIs that open late may be reachable after waiting.

\paragraph{Joint break insertion.} Inserting a break alone is rarely improving (it adds time without reward), and inserting a POI alone may violate the fatigue limit; we therefore evaluate a compound move that inserts a POI and the break together, plus a move that relocates the break. A final local-search polish applies relocate, swap, 2-opt and drop moves.

\paragraph{Exact solver.} For small $n$, a depth-first search with FIFO-based prefix pruning computes the optimum and is used for the gap study.

\section{Replanning and LLM Interface}\label{sec:replan}
\paragraph{Triggers.} Replanning is triggered by (i) a travel-time deviation above 25\% and 5\,min, (ii) infeasibility of the remaining route, or (iii) a drop of 20\% in the remaining weather score. A nowcast conditions the forecast scenarios on observations, and the travel-time belief is the damped mean of the last three legs. The replan minimizes $F$ with the stability penalty relative to the current plan.

\paragraph{Tool layer.} \sloppy The planner is exposed as four tools (\texttt{plan\_itinerary}, \texttt{replan\_itinerary}, \texttt{get\_weather\_risk} and \texttt{explain\_plan}) with JSON schemas, usable through function-calling APIs or an MCP server. The server is tested against two major versions of the MCP Python SDK. The LLM only supplies a specification and narrates results; all optimization is done by the solver.

\section{Experimental Setup}\label{sec:setup}
All instances are synthetic (random POI locations, windows, outdoor flags and scenario forecasts, with car travel); no real attraction or weather data are used. Instance seeds begin at 20000, disjoint from the seeds used during development. Unless stated, ALNS runs 1000 iterations. We report means with 95\% bootstrap confidence intervals (2000 resamples) and paired two-sided Wilcoxon signed-rank tests on matched instances.
\begin{itemize}[nosep]
\item \textbf{E1 comparison:} $n\in\{15,30,60\}$, weather in \{clear, mixed, heavy rain\}, 20 seeds each (180 instances), 10 methods. Baselines: preference greedy, hotel-distance sort, nearest neighbor, a permutation genetic algorithm (population 40, 120 generations, OX crossover, seeded with one score-ordered individual), and ablations. All methods are scored by $F$ under the full forecast.
\item \textbf{E2 exact gap:} $n\in\{6,\dots,10\}$, 30 seeds, ALNS with 100/300/1000 iterations against the exact optimum (complete in all cases).
\item \textbf{E3 replay:} 100 simulated days ($n{=}25$, 250 iterations) in which realized travel times, closures, alerts and weather differ from the plan; static versus adaptive with $\mu\in\{0,0.1,0.3,1,3\}$.
\item \textbf{E4 risk:} 40 instances ($n{=}25$), $\lambda\in\{0,0.25,0.5,0.75,1\}$. Each route is evaluated by its realized utility in every scenario: mean, CVaR$_{0.3}$ and worst scenario.
\item \textbf{E5 scaling and convergence.}
\end{itemize}
Runs used Python 3.13.18 on 2 CPU cores, commit \texttt{80add38e330b} (total 24 min).

\section{Results}\label{sec:results}
\subsection{Main comparison}
Table~\ref{tab:main} and Table~\ref{tab:paired} show that \whadro{} dominates the simple heuristics by a wide margin and beats the genetic algorithm at every size; the margin grows with $n$ (12.3\% at $n{=}60$). Ignoring weather costs 20.7\% and removing the break costs 28.6\%; \whadro{} used the break in 99\% of routes. The greedy construction plus polish is already strong, and ALNS adds a further significant gain. Two ablations show no difference: restricting ALNS to a single mean-weather scenario, and removing the weather-aware operators, are statistically indistinguishable from the full method in most cells.
\begin{table}[!htbp]\centering\footnotesize
\caption{Objective $F$ (mean and 95\% bootstrap CI) over 60 instances per size; last column is mean runtime at the largest size.}\label{tab:main}
\resizebox{\textwidth}{!}{%
\begin{tabular}{lcccr}
\toprule
Method & $n{=}15$ & $n{=}30$ & $n{=}60$ & s ($n{=}60$) \\
\midrule
Preference greedy & 1.08\,\scriptsize[0.98,1.17] & 1.07\,\scriptsize[0.88,1.24] & 1.16\,\scriptsize[0.99,1.33] & 0.0 \\
Hotel-distance sort & 1.28\,\scriptsize[1.18,1.38] & 1.24\,\scriptsize[1.12,1.36] & 1.30\,\scriptsize[1.17,1.42] & 0.0 \\
Nearest neighbor & 1.32\,\scriptsize[1.21,1.44] & 1.25\,\scriptsize[1.14,1.38] & 1.47\,\scriptsize[1.34,1.60] & 0.0 \\
Genetic algorithm & 2.47\,\scriptsize[2.35,2.58] & 2.95\,\scriptsize[2.78,3.12] & 3.53\,\scriptsize[3.38,3.68] & 3.2 \\
ALNS, weather-unaware & 2.07\,\scriptsize[1.93,2.20] & 2.63\,\scriptsize[2.43,2.85] & 3.29\,\scriptsize[3.06,3.52] & 4.1 \\
ALNS, mean-weather only & 2.52\,\scriptsize[2.39,2.63] & 3.16\,\scriptsize[2.98,3.35] & 3.97\,\scriptsize[3.81,4.14] & 3.3 \\
Greedy + polish (no ALNS) & 2.37\,\scriptsize[2.25,2.49] & 2.81\,\scriptsize[2.65,2.98] & 3.48\,\scriptsize[3.30,3.67] & 0.0 \\
WHADRO, no break & 2.06\,\scriptsize[1.97,2.14] & 2.44\,\scriptsize[2.32,2.58] & 3.00\,\scriptsize[2.88,3.12] & 1.1 \\
WHADRO, no weather operators & 2.52\,\scriptsize[2.39,2.64] & 3.15\,\scriptsize[2.99,3.32] & 3.99\,\scriptsize[3.83,4.16] & 3.7 \\
WHADRO (full) & 2.52\,\scriptsize[2.39,2.63] & 3.16\,\scriptsize[2.99,3.34] & 3.97\,\scriptsize[3.81,4.12] & 3.4 \\
\bottomrule
\end{tabular}}
\end{table}
\begin{table}[!htbp]\centering\footnotesize
\caption{Mean paired difference $F_{\textsc{Whadro}}-F_{\text{baseline}}$ (Wilcoxon $p$).}\label{tab:paired}
\begin{tabular}{lccc}
\toprule
Baseline & $n{=}15$ & $n{=}30$ & $n{=}60$ \\
\midrule
Preference greedy & +1.440 (<0.001) & +2.094 (<0.001) & +2.801 (<0.001) \\
Hotel-distance sort & +1.234 (<0.001) & +1.923 (<0.001) & +2.671 (<0.001) \\
Nearest neighbor & +1.195 (<0.001) & +1.908 (<0.001) & +2.497 (<0.001) \\
Genetic algorithm & +0.046 (<0.001) & +0.211 (<0.001) & +0.435 (<0.001) \\
ALNS, weather-unaware & +0.450 (<0.001) & +0.530 (<0.001) & +0.675 (<0.001) \\
ALNS, mean-weather only & -0.001 (0.753) & +0.001 (0.193) & -0.006 (0.638) \\
Greedy + polish (no ALNS) & +0.146 (<0.001) & +0.354 (<0.001) & +0.481 (<0.001) \\
WHADRO, no break & +0.461 (<0.001) & +0.717 (<0.001) & +0.968 (<0.001) \\
WHADRO, no weather operators & -0.005 (0.398) & +0.006 (0.739) & -0.021 (0.030) \\
\bottomrule
\end{tabular}
\end{table}
\begin{table}[!htbp]\centering\footnotesize
\caption{Objective by weather regime, pooled over sizes.}\label{tab:byweather}
\begin{tabular}{lccc}
\toprule
Weather & ALNS weather-unaware & ALNS mean-weather & WHADRO \\
\midrule
clear & 3.23\,\scriptsize[3.01,3.44] & 3.38\,\scriptsize[3.17,3.61] & 3.38\,\scriptsize[3.17,3.60] \\
heavy rain & 2.37\,\scriptsize[2.18,2.57] & 3.33\,\scriptsize[3.10,3.56] & 3.33\,\scriptsize[3.11,3.54] \\
mixed & 2.39\,\scriptsize[2.18,2.59] & 2.93\,\scriptsize[2.73,3.14] & 2.93\,\scriptsize[2.74,3.14] \\
\bottomrule
\end{tabular}
\end{table}

\subsection{Optimality gap}
Table~\ref{tab:gap} reports mean/maximum gap (\%). At 1000 iterations the mean gap is 0.37\% and ALNS is optimal on 130 of 150 instances, but the maximum is 15.7\%: a few instances trap the search, as seen with fewer iterations. Gaps are measured only for $n\le10$ and do not certify quality at larger sizes.
\begin{table}[!htbp]\centering\footnotesize
\caption{ALNS gap to the exact optimum, mean / max in \%.}\label{tab:gap}
\begin{tabular}{lccc}
\toprule
$n$ & 100 it. & 300 it. & 1000 it. \\
\midrule
6 & 0.17 / 3.2 & 0.14 / 3.2 & 0.00 / 0.0 \\
7 & 0.41 / 11.7 & 0.40 / 11.3 & 0.30 / 8.6 \\
8 & 0.66 / 5.7 & 0.38 / 5.7 & 0.29 / 5.7 \\
9 & 1.77 / 15.7 & 1.18 / 15.7 & 0.83 / 15.7 \\
10 & 1.07 / 12.2 & 0.74 / 6.9 & 0.43 / 4.2 \\
\bottomrule
\end{tabular}
\end{table}

\subsection{Weather risk}
Table~\ref{tab:risk} evaluates routes by realized utility per scenario. Weather-aware planning clearly helps relative to ignoring weather (CVaR$_{0.3}$ $p\,<0.001$). Adding a moderate risk weight ($\lambda{=}0.25$) improves the tail over $\lambda{=}0$ (CVaR $p\,=0.005$, worst scenario $p\,=0.004$) at almost no cost in mean, while $\lambda{=}1$ lowers the mean ($p\,<0.001$) without further tail gain. However, the single mean-weather variant attains tail values close to the best $\lambda$, so most of the benefit comes from using weather at all rather than from the CVaR term, and we do not claim the latter is necessary. Risk weighting works by choosing fewer outdoor stops.
\begin{table}[!htbp]\centering\footnotesize
\caption{Realized utility by scenario (mean, CVaR$_{0.3}$, worst), 40 instances.}\label{tab:risk}
\begin{tabular}{lcccc}
\toprule
Variant & Mean & CVaR$_{0.3}$ & Worst scenario & Outdoor stops \\
\midrule
weather-unaware & 3.57\,\scriptsize[3.39,3.74] & 3.10\,\scriptsize[2.93,3.26] & 2.89\,\scriptsize[2.73,3.06] & 5.3 \\
$\lambda{=}$0 & 3.80\,\scriptsize[3.65,3.94] & 3.51\,\scriptsize[3.36,3.65] & 3.37\,\scriptsize[3.22,3.53] & 3.0 \\
$\lambda{=}$0.25 & 3.79\,\scriptsize[3.64,3.95] & 3.58\,\scriptsize[3.45,3.72] & 3.43\,\scriptsize[3.28,3.58] & 2.5 \\
$\lambda{=}$0.5 & 3.75\,\scriptsize[3.61,3.90] & 3.55\,\scriptsize[3.41,3.70] & 3.41\,\scriptsize[3.26,3.57] & 2.2 \\
$\lambda{=}$0.75 & 3.68\,\scriptsize[3.53,3.83] & 3.51\,\scriptsize[3.37,3.66] & 3.39\,\scriptsize[3.24,3.55] & 2.0 \\
$\lambda{=}$1 & 3.64\,\scriptsize[3.50,3.80] & 3.50\,\scriptsize[3.36,3.65] & 3.42\,\scriptsize[3.27,3.58] & 1.7 \\
mean-weather ($\lambda{=}0$, 1 scenario) & 3.76\,\scriptsize[3.62,3.91] & 3.55\,\scriptsize[3.40,3.69] & 3.42\,\scriptsize[3.27,3.56] & 2.3 \\
\bottomrule
\end{tabular}
\end{table}
\begin{figure}[!htbp]\centering
\includegraphics[width=.48\textwidth]{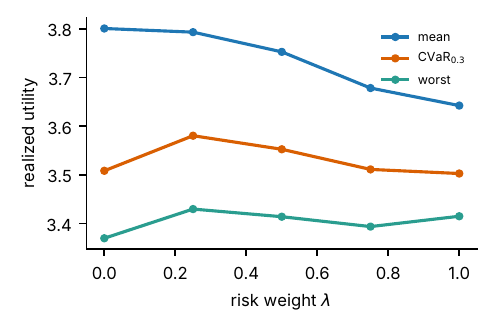}\hfill\includegraphics[width=.48\textwidth]{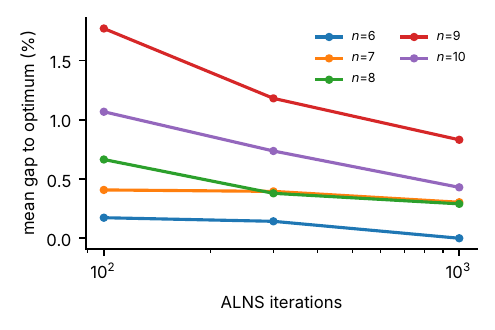}
\caption{Left: realized utility versus risk weight $\lambda$. Right: gap to optimum versus iterations.}
\end{figure}

\subsection{Replanning}
\begin{figure}[!htbp]\centering
\includegraphics[width=.48\textwidth]{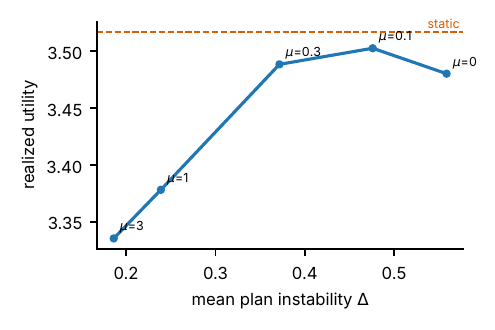}\hfill\includegraphics[width=.48\textwidth]{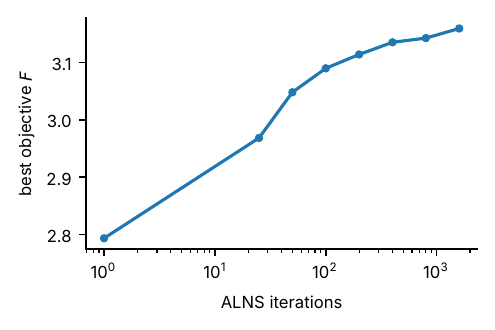}
\caption{Left: utility versus plan instability over $\mu$. Right: ALNS best objective versus iterations ($n{=}30$).}\label{fig:stab}
\end{figure}

Table~\ref{tab:replay} compares a static plan with adaptive replanning over 100 days. Adaptive replanning cuts mean lateness from 5.6 to 0.7 min at $\mu{=}0.1$ but does \emph{not} raise realized utility (3.52 versus 3.50, not significant), and high $\mu$ lowers it significantly. Our model gives a hard day end but only a lenient lateness penalty, so the static plan can profit from being late. The stability weight $\mu$ trades utility for fewer plan changes (Figure~\ref{fig:stab}). We therefore present replanning as a way to reduce lateness and control plan churn, not as a utility gain.
\begin{table}[!htbp]\centering\footnotesize
\caption{Replay over 100 days. $p$: Wilcoxon versus static on realized utility.}\label{tab:replay}
\begin{tabular}{lccccc}
\toprule
Policy & Realized utility & Late min & Replans & Instability $\Delta$ & $p$ vs static \\
\midrule
static & 3.52\,\scriptsize[3.39,3.65] & 5.61 & 0.00 & -- & -- \\
adaptive $\mu{=}$0 & 3.48\,\scriptsize[3.36,3.61] & 0.53 & 1.67 & 0.56 & 0.521 \\
adaptive $\mu{=}$0.1 & 3.50\,\scriptsize[3.38,3.64] & 0.69 & 1.67 & 0.48 & 0.943 \\
adaptive $\mu{=}$0.3 & 3.49\,\scriptsize[3.37,3.61] & 0.62 & 1.65 & 0.37 & 0.341 \\
adaptive $\mu{=}$1 & 3.38\,\scriptsize[3.25,3.52] & 0.26 & 1.44 & 0.24 & <0.001 \\
adaptive $\mu{=}$3 & 3.34\,\scriptsize[3.21,3.47] & 0.15 & 1.32 & 0.19 & <0.001 \\
\bottomrule
\end{tabular}
\end{table}

\subsection{Scaling and convergence}
\begin{figure}[!htbp]\centering\includegraphics[width=.95\textwidth]{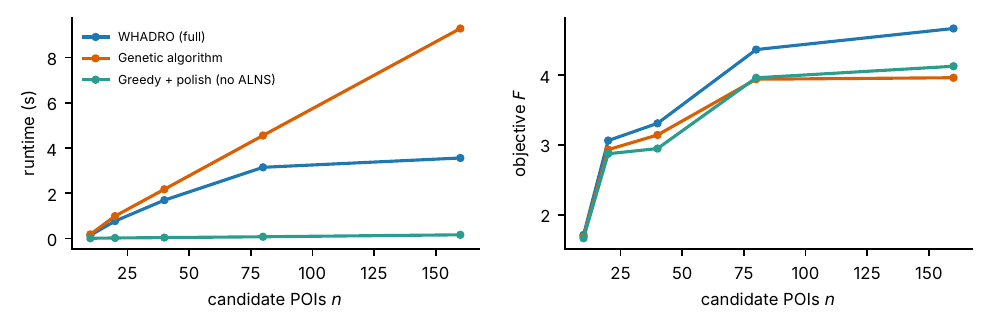}
\caption{Runtime and objective versus number of candidate POIs.}\label{fig:scale}
\end{figure}

Runtime grows roughly linearly: \whadro{} with 500 iterations takes 3.6 s at $n{=}160$ (Table~\ref{tab:scaling}, Figure~\ref{fig:scale}). Roughly 93\% of the improvement from 2.79 to 3.16 is reached by 400 iterations. At $n{=}160$ the greedy+polish baseline is competitive with the GA, so the main value of ALNS there is a moderate improvement over greedy.
\begin{table}[!htbp]\centering\footnotesize
\caption{Scaling: objective $F$ and runtime (s), 8 instances per size.}\label{tab:scaling}
\begin{tabular}{lccccc}
\toprule
$n$ & $F$ WHADRO & $F$ GA & $F$ greedy+polish & s WHADRO & s GA \\
\midrule
10 & 1.71 & 1.69 & 1.66 & 0.14 & 0.18 \\
20 & 3.06 & 2.93 & 2.87 & 0.77 & 0.99 \\
40 & 3.31 & 3.14 & 2.95 & 1.69 & 2.17 \\
80 & 4.36 & 3.94 & 3.96 & 3.15 & 4.56 \\
160 & 4.67 & 3.96 & 4.13 & 3.56 & 9.29 \\
\bottomrule
\end{tabular}
\end{table}

\section{Discussion and Limitations}
\textbf{Synthetic data only.} We have no real POI, travel or forecast data; weather sensitivities and the saturating response are hand-set, and scenario forecasts are assumed calibrated. The size of the weather benefit therefore depends on our generator, and conclusions about real cities are untested. \textbf{Objective-based evaluation.} Methods are compared by the model's own objective, not by traveler satisfaction; no user study was done. \textbf{Negative results.} Weather-aware operators and the CVaR term did not beat simpler variants; replanning did not raise utility. \textbf{Optimality.} The exact comparison covers $n\le10$, and some instances show gaps above 10\% at 1000 iterations. \textbf{Baselines.} The GA is our own implementation with default parameters and was not tuned, and we did not compare against multi-objective methods such as NSGA-II or against published tourist-planning codes. \textbf{Scope.} One day, one traveler, one hotel; no multi-day or group planning. \textbf{Related work.} We did not read the full text of the closest weather-aware planner \citep{lichoi2026}.

\section{Conclusion}
A hotel-anchored TD-OPTW with scenario-based weather scoring, a joint break insertion and ALNS gives consistent gains over weather-unaware, break-free and genetic-algorithm baselines on synthetic data, and is near-optimal on small instances. Risk weighting and replanning have more modest effects, which we report openly. Real-data validation and user studies are the necessary next steps.

\section*{Reproducibility}
Code, tests, CI workflows, raw results and the scripts that generate every table and figure are available at \repourl{} (\texttt{paper/run\_experiments.py}, \texttt{paper/analyze.py}). Results were produced at commit \texttt{80add38e330b}.

\FloatBarrier
\bibliographystyle{plainnat}
\bibliography{refs}

\begin{thebibliography}{12}
\providecommand{\natexlab}[1]{#1}
\providecommand{\url}[1]{\texttt{#1}}
\expandafter\ifx\csname urlstyle\endcsname\relax
  \providecommand{\doi}[1]{doi: #1}\else
  \providecommand{\doi}{doi: \begingroup \urlstyle{rm}\Url}\fi

\bibitem[Gavalas et~al.(2014)Gavalas, Konstantopoulos, Mastakas, and
  Pantziou]{gavalas2014}
Damianos Gavalas, Charalampos Konstantopoulos, Konstantinos Mastakas, and
  Grammati Pantziou.
\newblock A survey on algorithmic approaches for solving tourist trip design
  problems.
\newblock \emph{Journal of Heuristics}, 20\penalty0 (3):\penalty0 291--328,
  2014.

\bibitem[Golden et~al.(1987)Golden, Levy, and Vohra]{golden1987}
Bruce~L. Golden, Larry Levy, and Rakesh Vohra.
\newblock The orienteering problem.
\newblock \emph{Naval Research Logistics}, 34\penalty0 (3):\penalty0 307--318,
  1987.

\bibitem[Gunawan et~al.(2016)Gunawan, Lau, and Vansteenwegen]{gunawan2016}
Aldy Gunawan, Hoong~Chuin Lau, and Pieter Vansteenwegen.
\newblock Orienteering problem: A survey of recent variants, solution
  approaches and applications.
\newblock \emph{European Journal of Operational Research}, 255\penalty0
  (2):\penalty0 315--332, 2016.

\bibitem[Hersbach et~al.(2020)]{hersbach2020}
Hans Hersbach et~al.
\newblock The {ERA5} global reanalysis.
\newblock \emph{Quarterly Journal of the Royal Meteorological Society},
  146\penalty0 (730):\penalty0 1999--2049, 2020.

\bibitem[Ichoua et~al.(2003)Ichoua, Gendreau, and Potvin]{ichoua2003}
Soumia Ichoua, Michel Gendreau, and Jean-Yves Potvin.
\newblock Vehicle dispatching with time-dependent travel times.
\newblock \emph{European Journal of Operational Research}, 144\penalty0
  (2):\penalty0 379--396, 2003.

\bibitem[Li and Choi(2026)]{lichoi2026}
Shuang Li and Ka-Cheng Choi.
\newblock Multi-objective optimization of itinerary planning based on weather
  changes and user preferences.
\newblock \emph{Mathematics}, 14\penalty0 (11):\penalty0 1949, 2026.

\bibitem[Pisinger and Ropke(2007)]{pisinger2007}
David Pisinger and Stefan Ropke.
\newblock A general heuristic for vehicle routing problems.
\newblock \emph{Computers \& Operations Research}, 34\penalty0 (8):\penalty0
  2403--2435, 2007.

\bibitem[Rockafellar and Uryasev(2000)]{rockafellar2000}
R.~Tyrrell Rockafellar and Stanislav Uryasev.
\newblock Optimization of conditional value-at-risk.
\newblock \emph{Journal of Risk}, 2\penalty0 (3):\penalty0 21--42, 2000.

\bibitem[Ropke and Pisinger(2006)]{ropke2006}
Stefan Ropke and David Pisinger.
\newblock An adaptive large neighborhood search heuristic for the pickup and
  delivery problem with time windows.
\newblock \emph{Transportation Science}, 40\penalty0 (4):\penalty0 455--472,
  2006.

\bibitem[Vansteenwegen et~al.(2011)Vansteenwegen, Souffriau, and
  Van~Oudheusden]{vansteenwegen2011}
Pieter Vansteenwegen, Wouter Souffriau, and Dirk Van~Oudheusden.
\newblock The orienteering problem: A survey.
\newblock \emph{European Journal of Operational Research}, 209\penalty0
  (1):\penalty0 1--10, 2011.

\bibitem[Verbeeck et~al.(2014)Verbeeck, S{\"o}rensen, Aghezzaf, and
  Vansteenwegen]{verbeeck2014}
C{\'e}dric Verbeeck, Kenneth S{\"o}rensen, El-Houssaine Aghezzaf, and Pieter
  Vansteenwegen.
\newblock A fast solution method for the time-dependent orienteering problem.
\newblock \emph{European Journal of Operational Research}, 236\penalty0
  (2):\penalty0 419--432, 2014.

\bibitem[Verbeeck et~al.(2016)Verbeeck, Vansteenwegen, and
  Aghezzaf]{verbeeck2016}
C{\'e}dric Verbeeck, Pieter Vansteenwegen, and El-Houssaine Aghezzaf.
\newblock Solving the stochastic time-dependent orienteering problem with time
  windows.
\newblock \emph{European Journal of Operational Research}, 255\penalty0
  (3):\penalty0 699--718, 2016.

\end{thebibliography}
\end{document}